\pdfoutput=1
\documentclass[11pt]{article}
\PassOptionsToPackage{hyperfootnotes=false}{hyperref}
\usepackage[preprint]{acl}
\usepackage{times}
\usepackage{latexsym}
\usepackage[T1]{fontenc}
\usepackage[utf8]{inputenc}
\usepackage{microtype}
\usepackage{inconsolata}
\usepackage{graphicx}
\usepackage{booktabs}
\usepackage{multirow}
\usepackage{amsmath,amssymb}
\usepackage{xcolor}
\usepackage{colortbl}
\usepackage{enumitem}
\usepackage{array}

\newcommand{\sys}{InfiniSense}
\newcommand{\loc}{Locator}
\newcommand{\zoom}{Zoomer}
\newcommand{\memeye}{MemEye}
\newcommand{\gallery}{Mem-Gallery}

\renewcommand{\arraystretch}{0.97}

\title{InfiniSense: Delivering the Visual Evidence a Question Names in Long-Term Multimodal Memory}

\author{Suozhao Ji$^{1}$\thanks{\raggedright Code: \url{https://github.com/infinigence/Infini-Memory/tree/main/mem-sense}},
Baodong Wu$^{1}$\thanks{Corresponding author: \href{mailto:wubd.cs@gmail.com}{\texttt{wubd.cs@gmail.com}}.},
Yuxuan Wu$^{1,3}$, Zehao Wang$^{1,2}$, Lei Xia$^{1}$ \\
\bfseries Zhenhua Zhu$^{2}$, Boxun Li$^{1}$, Guohao Dai$^{4,1}$, Yu Wang$^{2}$ \\[2pt]
{\normalfont $^{1}$Infinigence-AI, $^{2}$Tsinghua University, $^{3}$Tongji University} \\
{\normalfont $^{4}$Shanghai Jiao Tong University}}

\hypersetup{
  pdftitle={InfiniSense: Delivering the Visual Evidence a Question Names in Long-Term Multimodal Memory},
  pdfauthor={Suozhao Ji, Baodong Wu, Yuxuan Wu, Zehao Wang, Lei Xia, Zhenhua Zhu, Boxun Li, Guohao Dai, Yu Wang}
}

\begin{document}
\maketitle

%% =====================================================================
\begin{abstract}
LLM agents increasingly work with screenshots, photos and documents, so long-term memory must carry visual evidence: images seen once, weeks earlier, that a later question depends on. Delivering the right evidence is the bottleneck. A fixed evidence budget can fill with near-duplicate frames of the right session before the image a question names is reached, and a delivered image may be too small for the asked detail to be read. We present \sys{}, a long-term multimodal memory that treats stored images as addressable evidence. Its delivery is calibrated: retrieval keys index images without being delivered, each image is charged 1,024 tokens, and two of the twelve image slots are reserved for reranked session images. During evidence assembly, two subagents act as pointers: a \loc{} resolves each item a question names to at most one stored image and appends the ones not yet delivered, and a \zoom{} boxes the region that holds the needed detail, to which the system appends an enlarged crop of the original pixels. Both return only identifiers from a candidate set they were shown or boxes on delivered images, so every addition is checkable against the stored pixels. With one answering model and judge for every system, \sys{} reaches 89.0 exact match and 79.8 judged accuracy on \memeye{}, 7.5 and 7.2 points above the best of eight baselines, holds first place under a second model backbone (91.3 and 78.6), and reaches 89.7 on \gallery{}.
\end{abstract}

%% =====================================================================
\section{Introduction}\label{sec:intro}

LLM agents increasingly work with screenshots, photos and documents, so long-term memory must retain images alongside dialogue and answer later questions about them. The visual evidence such a question needs is usually a small, sparse part of one stored image: a reading on a dashboard, the value of a card, the last frame of a route. Current multimodal memories lose this pixel-level detail at two points. At write time, a text summary of an image omits what the summary did not foresee being asked, and when text and image are both present the answering model tends to rely on the text and under-use the image. At recall time, embeddings and rerankers place near-duplicate frames of the same session side by side, so the frame that holds the key pixels is easily ranked out. Higher resolution is no remedy: more pixels mean more tokens and more visual clutter. The evidence must instead be addressed: locate the stored image a question refers to and the region that matters, and hand the answering model the original pixels and a local high-resolution crop.

\begin{figure*}[t]
\centering
\includegraphics[width=\textwidth]{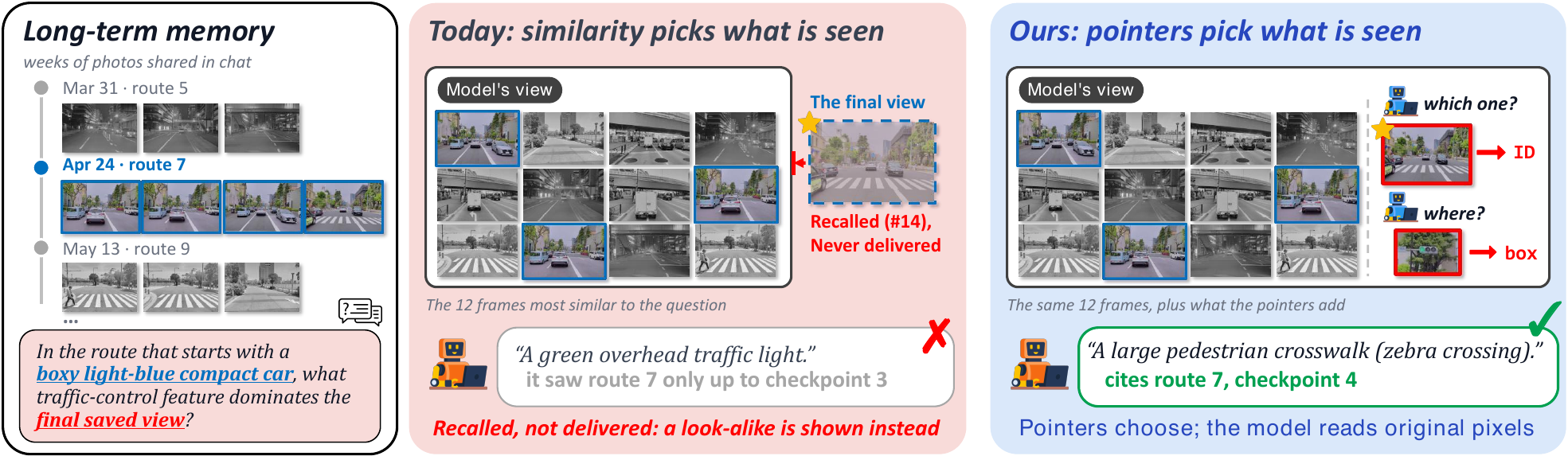}
\caption{Recalled, not delivered, and repaired by pointing (\memeye{}, Outdoor Navigation). (a) Weeks of shared photos across routes; route 7, whose first checkpoint sits behind the boxy light-blue compact car the question names. (b) A raw-evidence pipeline delivers the twelve frames its joint image--text ranking places first: three of them are from the named route and all stop at checkpoint 3, because the frame that shows the final view ranks 14th and the twelve-image delivery budget (\S\ref{sec:method:pipeline}) is already filled. The limit applies to delivered images, not to retrieval depth. (c) The \loc{} resolves the items the question names to stored frames and appends the missing checkpoint; the \zoom{} boxes the crosswalk in it. The answering model cites route 7, checkpoint 4 and answers with the wide pedestrian crossing.}\label{fig:teaser}
\end{figure*}

Keeping the original images and retrieving them at answering time is the natural answer and removes the bottleneck of writing captions at storage time. We built that pipeline: raw turns and images are stored, retrieved by joint image--text embeddings and BM25, and delivered as original pixels to the answering model (\S\ref{sec:method:pipeline}). Retrieving the right session, however, does not imply delivering the right image. In Figure~\ref{fig:teaser} the question names a route by the car at its start. Twelve frames are retrieved and delivered, three of them from that route and all stopping at checkpoint~3: the frame that shows the final view ranks 14th, and the twelve slots are filled before it is reached. Retrieval succeeded; delivery stopped one frame short.

The failure is systematic. A question often identifies an image by an appearance or an order that the dialogue never states; similarity and reranking scores then do not separate the named image from its near-duplicates, and the higher-ranked near-duplicate is delivered in its place. We call two images \emph{near-duplicates} when they belong to the same session and record the same scene a moment apart; they sit close in embedding space but are not interchangeable as evidence. Even when the named image is delivered, the detail the answer needs---a small number, a count, a card value---may cover too few pixels to be read at delivery resolution. An error analysis of the pipeline (Appendix~\ref{app:diagnosis}) attributes most imperfect answers to these two stages, and the gains of \sys{} concentrate where the analysis predicts (\S\ref{sec:exp:analysis}).

Adding evidence in the usual ways does not close the gap. A vision--language subagent that appends the images it judges relevant lowers accuracy on the questions whose additions miss the clue (\S\ref{sec:exp:compare}), and sending every supplementary image at high detail, or delivering model-written descriptions, fares no better.

\sys{} therefore treats stored images as addressable evidence. Before the pointers act, delivery is calibrated: retrieval keys index images without being delivered, images are charged 1,024 tokens instead of 2,048, and two of the twelve slots are reserved for session supplementation (\S\ref{sec:method:pipeline}). During evidence assembly, two subagents act as pointers (\S\ref{sec:method:contract}): they return only identifiers from a candidate set they were shown, or boxes on delivered images. An identifier either names a shown candidate or is dropped, so every addition can be checked against the stored evidence. The \loc{} (\S\ref{sec:method:locator}) matches each item a question singles out to at most one image of the retrieved sessions, delivered ones included, and appends only what is missing. The \zoom{} (\S\ref{sec:method:zoomer}) boxes, on those images, the region holding the detail the question needs, and the system appends an enlarged crop of the original pixels.

With one answering model and judge for every system, \sys{} leads eight baselines on \memeye{} in exact match (89.0 against 81.5) and judged accuracy (79.8 against 72.6), leads them again under a second model backbone (91.3 and 78.6), and reaches 89.7 on \gallery{} (\S\ref{sec:exp:main}). Of the images the \loc{} appends, 39\% are annotated clue images, against 19\% for a reranker that chooses images by relevance (\S\ref{sec:exp:compare}); on multiple choice, the questions it changes gain 11.1 points against the variant that removes it (\S\ref{sec:exp:ablation}). The gains follow the diagnosis: they concentrate on the tasks whose questions name screens and views (Figure~\ref{fig:tasks}); on \gallery{}, where 143 of 202 errors deliver every clue image, neither subagent has a measurable effect, and the gain over the raw pipeline comes from delivery calibration alone (Appendix~\ref{app:budget}).

\section{Related Work}\label{sec:related}

\paragraph{Long-term conversational memory.} Memory systems for LLM agents decide what to store and how to update it: summaries that decay over time~\citep{zhong2024memorybank}, paging between context and external storage~\citep{packer2023memgpt}, reflections over an event stream~\citep{park2023generative}, extracted facts with add, update and delete operations~\citep{chhikara2025mem0}, temporal knowledge graphs~\citep{rasmussen2025zep}, linked notes~\citep{xu2025amem} and hierarchical memory tiers~\citep{kang2025memoryos}. Most of these systems rewrite or compress dialogue into text. Long-term dialogue evaluations often use text~\citep{xu2022msc,wu2025longmemeval}, though {LoCoMo} also includes image exchanges and multimodal dialogue generation~\citep{maharana2024locomo}. \sys{} keeps raw turns and images and defers interpretation to answering time.

\paragraph{Multimodal retrieval and agent memory.} Multimodal retrieval-augmented generation retrieves images with text~\citep{chen2022murag,hu2023reveal}, retrieves page images directly~\citep{faysse2025colpali,yu2025visrag} or routes across modalities~\citep{yeo2026universalrag}. Multimodal memory systems store images alongside dialogue: as episodic and semantic memory built from video~\citep{long2026m3agent}, as typed memories managed by cooperating agents~\citep{wang2025mirix}, as raw messages paired with semantic observations~\citep{feng2026m2a}, with reliability scores for each item~\citep{lu2026mma}, with retrieval routed by the modality a question needs~\citep{kang2026vmem}, or as a graph of episodes from which a learned selector chooses the form of evidence to pass on~\citep{zhang2026hivemem}. Benchmarks probe visual evidence in long conversations~\citep{bei2026memgallery,ren2026memlens,guo2026memeye} and in interactive settings~\citep{tang2026dmvbench,liu2026worldmemarena}. \citet{jiang2026delivered} distinguish retrieval from delivery. On {MemLens}, providing visual content instead of withholding it yields a larger gain than perfecting retrieval. When high-quality captions are already available, the additional gain from pixels is smaller than that from perfecting retrieval. We retain original images, readable identifiers and timestamps and study a different failure: even when delivered items are pixels with identifiers, the item the question names may not be among them, or may be unreadable at delivery resolution. Our subagents decide \emph{which} image and \emph{which region}, not the form of delivery.

\paragraph{Adaptive retrieval and evidence selection.} Hybrid retrieval combines lexical matching~\citep{robertson2009bm25} with dense retrieval~\citep{karpukhin2020dpr}, fuses rankings by reciprocal rank~\citep{cormack2009rrf} and reranks with cross-encoders~\citep{nogueira2019passage}. Adaptive methods decide when to retrieve again~\citep{asai2024selfrag,jiang2023flare} and compress or annotate what was retrieved~\citep{xu2024recomp,yu2024chainofnote}. All of them select evidence by its relevance to the query. The \loc{} instead resolves the items a question refers to and checks them against what has already been delivered, a signal that relevance ranking does not carry; a subagent that selects by relevance alone hurts (\S\ref{sec:exp:compare}).

\paragraph{Visual search and zooming.} Multimodal LLMs miss small details in large images, and several methods search within an image for the region to inspect: guided visual search~\citep{wu2024vstar}, tree-based zooming~\citep{shen2025zoomeye}, training-free cropping guided by the model's own attention~\citep{zhang2025mllmsknow} and reinforcement learning to reason with crops~\citep{zheng2026deepeyes}. These methods operate on one given image during reasoning. The \zoom{} operates inside a memory: it acts only on images the \loc{} has tied to the question, appends crops of stored originals as additional evidence and leaves the answering model unchanged.

%% =====================================================================

%% =====================================================================
\section{Method}\label{sec:method}

\begin{figure*}[t]
\centering
\includegraphics[width=\textwidth]{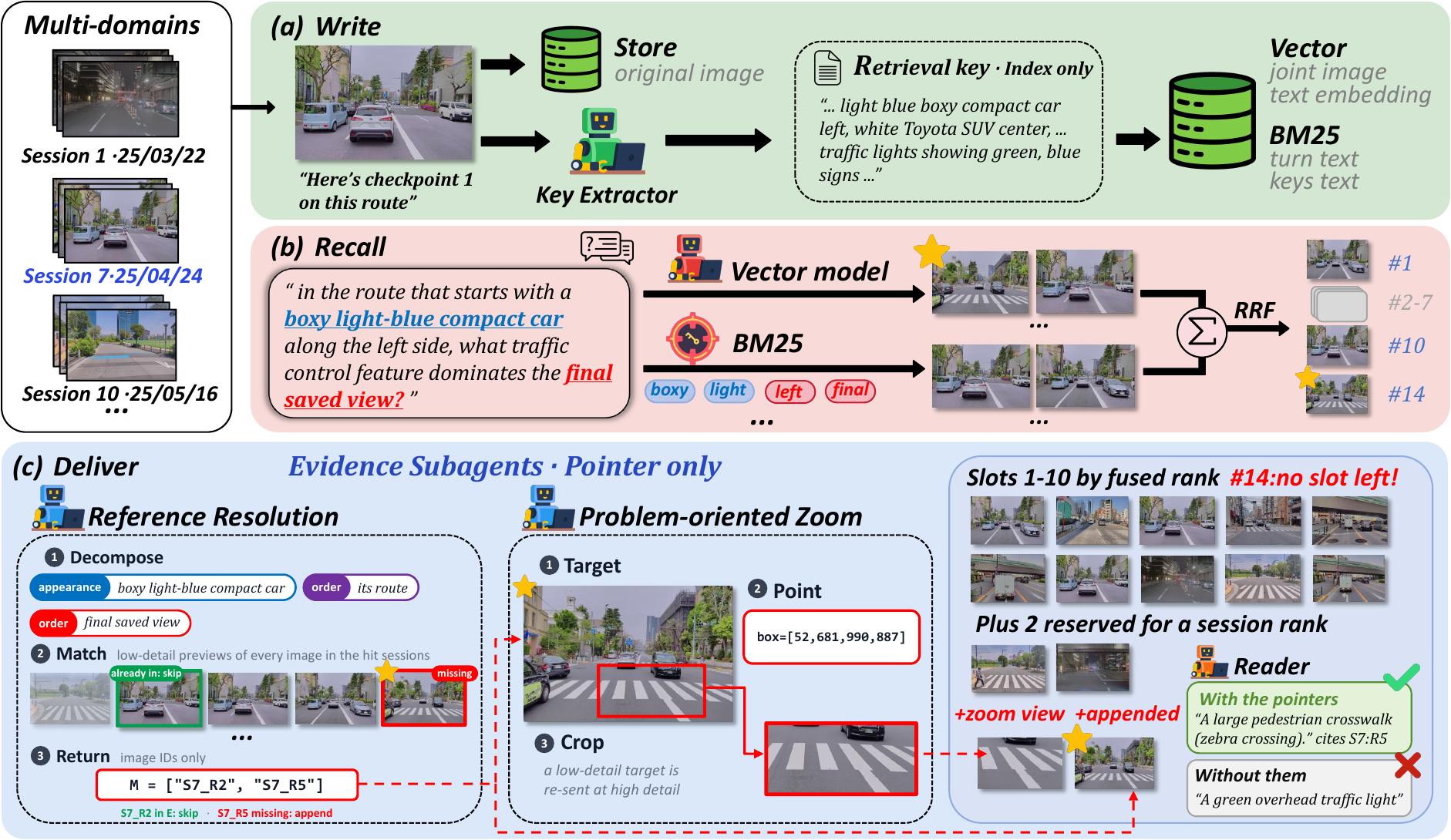}
\caption{Overview of \sys{}. (a) Write: raw turns and images are stored; a vision--language model writes a retrieval key for each image, used only to index it. (b) Recall: joint image--text embeddings and BM25 are fused by reciprocal rank. (c) Deliver: original turns and images are assembled under a slot budget with two slots reserved for reranked session images; two pointer-only subagents then append what is missing. Reference resolution (\loc{}) decomposes the items a question names and matches each to one stored image, returning identifiers only; problem-oriented zoom (\zoom{}) boxes, on the images the \loc{} matched, the region the question needs and re-sends that crop at high detail. Generated descriptions stay internal. Only validated image IDs and boxes select visual evidence for the reader.}\label{fig:overview}
\end{figure*}

\subsection{Raw-evidence memory pipeline}\label{sec:method:pipeline}

\paragraph{Write.} Each observation is split into retrieval units that point back to it: text chunks of at most 2,000 characters, split at the nearest whitespace past the midpoint, one unit per image paired with up to 1,500 characters of its turn text, and a text-only copy of short image turns. For each distinct image, a vision--language model writes a \emph{retrieval key} of at most 400 characters listing the readable text and numbers, names, main objects and scene (Appendix~\ref{app:prompts}). The key becomes an additional text unit pointing to its image; it is indexed but never delivered: a hit on a key delivers the original turn and image. All units are embedded with Qwen3-VL-Embedding~\citep{li2026qwen3vl}.

\paragraph{Recall.} The vector channel embeds the question (with each question image, if any) and returns the top 40 units; BM25~\citep{robertson2009bm25} returns another 40. Reciprocal rank fusion~\citep{cormack2009rrf} scores each unit $d$ by
\begin{equation}
s(d) \;=\; \sum_{c\in\{v,b\}} \frac{1}{k + r_c(d)}, \qquad k = 60,
\label{eq:rrf}
\end{equation}
where $r_c(d)$ is the rank of $d$ in channel $c$ ($\infty$ if the channel does not return it). The top 32 units are kept, with at most two per observation.

\paragraph{Deliver.} Base assembly walks the fused ranking and adds each observation's full text and original images, labelling every image with its observation. A budget limits the base evidence set $E$ to
\begin{equation}
\sum_{i\in E} \hat{t}_i \le 16{,}000,\quad |E_{\mathrm{img}}| \le 12,
\label{eq:budget}
\end{equation}
where $\hat{t}_i$ is the estimated token cost of item $i$. We charge 1{,}024 tokens per image, close to the 450--950 the answering model consumes, and cap image data at 4\,MiB. All three limits apply to base assembly only (Appendix~\ref{app:budget}). Base assembly stops at 10 images and reserves 2 slots for \emph{session supplementation}, which reranks the not-yet-delivered images of the retrieved sessions against the question and adds the best one per session at low detail. The subagents of \S\ref{sec:method:contract} then append outside this budget, at most two images with the first 512 characters of their turn text and at most two crops, none charged against the 16{,}000 tokens, the twelve image slots or the 4\,MiB; the final evidence set holds at most 16 image inputs. We call the retrieval keys, the per-image allowance and the reserved slots \emph{delivery calibration}. The answering model is called once and returns an answer with citations.

\subsection{The pointer-only contract}\label{sec:method:contract}

We let vision--language models act as subagents under three rules, each of which keeps the evidence checkable:
\begin{enumerate}[leftmargin=*,itemsep=1pt,topsep=2pt]
\item \textbf{Pointers only.} A subagent returns identifiers from a candidate set it was shown, or boxes in normalized coordinates on delivered images. Identifiers outside the candidate set are dropped.
\item \textbf{Append, never replace.} Subagents run after the evidence is assembled and only add to it; delivered text, images and their order are kept.
\item \textbf{Fail closed.} If a subagent call fails or returns malformed output, the evidence is exactly what it would have been without the subagent.
\end{enumerate}
The rules make a subagent's mistake checkable and bounded: a pointer can be checked against the evidence, and a wrong one can only add an image.

\subsection{\loc{}: referent resolution}\label{sec:method:locator}

\paragraph{Decomposer.} A text-only call reads the question and lists the items it singles out for inspection, each with a short self-contained description and a kind: \emph{appearance} (identified by name or look), \emph{order} (by time or position) or \emph{set} (every member of a group). If there is no appearance or order item, the \loc{} stops.

\paragraph{Matcher.} The candidates $\mathcal{C}$ are all images in the retrieved sessions, in history order and \emph{including those already delivered}, up to 60. Each is shown as a low-detail thumbnail with its identifier, session, date and the first 200 characters of its turn text. For each appearance or order item $u$, the matcher returns
\begin{equation}
i^\star \;=\; \arg\max_{i \,\in\, \mathcal{C} \cup \{\varnothing\}} f_\theta(u, i),
\label{eq:match}
\end{equation}
the identifier of the single image it refers to, or null ($\varnothing$), where $f_\theta(u,i)$ is the matcher's judgement that candidate $i$ shows item $u$. It runs at low reasoning effort with an output limit of 16{,}384 tokens.

\paragraph{Append the missing.} The matcher's answer is compared with the delivered set. If the matched image is already in the evidence, nothing is added; otherwise the image is appended outside the budget of Eq.~\eqref{eq:budget} with the first 512 characters of its turn text, at most two images per question. Because the candidate set includes the delivered images, the matcher can recognize an item that has already arrived, and most questions receive no additional image (on \memeye{}, only about 30\% do); unlike a relevance-based selector, it answers a closed question about a named item and may answer null.

\subsection{\zoom{}: question-directed zoom}\label{sec:method:zoomer}

The \zoom{} acts on the images the \loc{} matched that are in the final evidence, up to two. It receives the question and each target image at high detail (long side 1,024 pixels) and returns, for each image, one box $B=(x_0,y_0,x_1,y_1)\in[0,1]^4$ (the model is prompted on an integer 0--1000 grid, divided by 1,000) that contains the small text, numbers or fine details, or null if no close look is needed. The system cuts the box, with a 3\% margin, from the original image, enlarges it by
\begin{equation}
\alpha \;=\; \min\Bigl(2,\; \tfrac{1{,}536}{\max(w, h)}\Bigr),
\label{eq:scale}
\end{equation}
where $w$ and $h$ are the crop's sides in pixels, and appends the crop at high detail after the source image, labelled as a detail of that image. Boxes with area above $0.64$ are skipped; a target delivered at low detail by session supplementation is raised to high detail.

\subsection{Composition and cost}\label{sec:method:compose}

The subagents run in sequence after base assembly and session supplementation: decomposer, matcher, then the \zoom{} on the matched images in the evidence. Per question, \sys{} makes three subagent calls in the standard case, adding two appended images and two crops outside the base budget; windowed matching and retries add calls, and the answering model is still called once. They add 9\% to the input tokens of the answering call on \memeye{} and 3\% on \gallery{}; the median time to assemble evidence grows from 2.3 to 44.2\,s (Appendix~\ref{app:cost}).

%% =====================================================================
\begingroup
\renewcommand{\topfraction}{0.9}
\renewcommand{\textfraction}{0.1}
\begin{table*}[!t]
\centering
\scriptsize
\setlength{\tabcolsep}{1.5pt}
\renewcommand{\arraystretch}{0.96}
\begin{tabular*}{\textwidth}{@{\extracolsep{\fill}}ll cccc @{\hspace{7pt}} cccc @{\hspace{7pt}} cccc @{\hspace{7pt}} c@{}}
\toprule
\multicolumn{2}{@{}l}{\multirow{2}{*}{\textit{System}}} & \multicolumn{4}{c}{\begin{tabular}[b]{@{}c@{}}\textbf{Y1}\\[-0.5pt] {\fontsize{6.4}{7.2}\selectfont atomic retrieval}\end{tabular}} & \multicolumn{4}{c}{\begin{tabular}[b]{@{}c@{}}\textbf{Y2}\\[-0.5pt] {\fontsize{6.4}{7.2}\selectfont relational association}\end{tabular}} & \multicolumn{4}{c}{\begin{tabular}[b]{@{}c@{}}\textbf{Y3}\\[-0.5pt] {\fontsize{6.4}{7.2}\selectfont evolutionary synthesis}\end{tabular}} & \multirow{2}{*}{\textit{Avg.}} \\
\cmidrule(lr){3-6}\cmidrule(lr){7-10}\cmidrule(lr){11-14}
\multicolumn{2}{@{}l}{} & X1 & X2 & X3 & X4 & X1 & X2 & X3 & X4 & X1 & X2 & X3 & X4 & \\
\midrule
\multicolumn{15}{@{}c@{}}{\footnotesize\textit{Visual granularity} X1 (scene) $\longrightarrow$ X4 (pixel)}\\
\midrule
\multicolumn{15}{c}{\textbf{DeepSeek-V4.1-Flash-1017}} \\
\midrule
Mem0 & EM & 92.5 & 70.0 & 56.1 & 52.5 & 58.3 & 68.8 & 66.5 & 63.1 & 65.6 & \underline{80.0} & 38.9 & 57.8 & 64.2 \\
 & Judge & 75.0 & 53.1 & 57.4 & 27.5 & 51.7 & 55.6 & 58.5 & 54.0 & 56.2 & \underline{70.0} & 55.6 & 32.7 & 53.9 \\
\addlinespace[1.6pt]
A-Mem & EM & 82.5 & 58.3 & 38.2 & 52.5 & 46.7 & 53.6 & 49.6 & 52.9 & 78.1 & 45.0 & 66.7 & 39.4 & 55.3 \\
 & Judge & 55.0 & 34.4 & 32.4 & 37.5 & 55.0 & 46.3 & 41.5 & 36.2 & 75.0 & 60.0 & 61.1 & 44.2 & 48.2 \\
\addlinespace[1.6pt]
MemoryOS & EM & 90.0 & 60.0 & 44.3 & 53.8 & 61.7 & 47.3 & 55.1 & 42.2 & 78.1 & 65.0 & 80.6 & 36.5 & 59.5 \\
 & Judge & 40.0 & 31.2 & 33.1 & 37.5 & 51.7 & 20.4 & 31.4 & 28.7 & 50.0 & 60.0 & 61.1 & 28.8 & 39.5 \\
\midrule
FC(V) & EM & \textbf{100.0} & 61.7 & 70.9 & 40.0 & \textbf{91.7} & 76.8 & 68.6 & 61.2 & \textbf{100.0} & \textbf{85.0} & \textbf{91.7} & 38.5 & 73.8 \\
 & Judge & 65.0 & 40.6 & 60.8 & 32.5 & \textbf{90.0} & 61.1 & 46.6 & 43.7 & 81.2 & 40.0 & 44.4 & 32.7 & 53.2 \\
\addlinespace[1.6pt]
SRAG(V) & EM & 90.0 & \underline{93.3} & \textbf{90.5} & 80.0 & 78.3 & 64.3 & 75.0 & 52.6 & \textbf{100.0} & \textbf{85.0} & 75.0 & 43.3 & 77.3 \\
 & Judge & \underline{95.0} & 78.1 & \underline{84.5} & \textbf{92.5} & 80.0 & 55.6 & 67.8 & 48.3 & 81.2 & \textbf{80.0} & \textbf{72.2} & 36.5 & \underline{72.6} \\
\addlinespace[1.6pt]
MIRIX & EM & 80.0 & 90.0 & 78.4 & \textbf{87.5} & 79.2 & \underline{86.6} & 72.9 & 71.8 & \textbf{100.0} & 75.0 & \textbf{91.7} & 64.4 & \underline{81.5} \\
 & Judge & 85.0 & 75.0 & 59.5 & 57.5 & 61.7 & \underline{68.5} & 67.8 & \underline{70.7} & \textbf{87.5} & 60.0 & 61.1 & 44.2 & 66.5 \\
\addlinespace[1.6pt]
MMA & EM & 75.0 & 81.7 & \underline{80.1} & 80.0 & 50.8 & 54.5 & 55.5 & 44.0 & 93.8 & 70.0 & \textbf{91.7} & 26.0 & 66.9 \\
 & Judge & 70.0 & \underline{84.4} & 77.7 & 80.0 & 56.7 & 42.6 & 54.2 & 42.5 & 68.8 & 30.0 & \textbf{72.2} & 23.1 & 58.5 \\
\addlinespace[1.6pt]
M2A & EM & \underline{97.5} & 73.3 & 64.9 & 72.5 & 83.3 & 83.0 & \textbf{83.5} & \textbf{81.0} & 90.6 & 60.0 & \textbf{91.7} & \underline{71.2} & 79.4 \\
 & Judge & 65.0 & 68.8 & 66.9 & 67.5 & \underline{83.3} & 66.7 & \textbf{74.6} & \textbf{75.3} & 81.2 & 60.0 & 61.1 & \underline{63.5} & 69.5 \\
\midrule
\rowcolor{gray!14} \textbf{\sys{}} & EM & \textbf{100.0} & \textbf{97.2} & \textbf{90.5} & \underline{86.7} & \underline{86.1} & \textbf{96.4} & \underline{79.1} & \underline{80.0} & \underline{97.9} & \textbf{85.0} & \underline{90.7} & \textbf{77.7} & \textbf{89.0} \\
\rowcolor{gray!14}  & Judge & \textbf{96.7} & \textbf{90.6} & \textbf{85.6} & \underline{86.7} & 73.9 & \textbf{77.8} & \underline{74.3} & 70.5 & \underline{83.3} & \textbf{80.0} & \underline{68.5} & \textbf{69.9} & \textbf{79.8} \\
\midrule
\multicolumn{15}{c}{\textbf{GPT-6-luna}} \\
\midrule
Mem0 & EM & \textbf{100.0} & 66.7 & 61.1 & 56.2 & 66.7 & 74.1 & 65.7 & \underline{64.7} & 68.8 & 75.0 & 47.2 & 56.7 & 66.9 \\
 & Judge & \underline{85.0} & 40.6 & 24.3 & 40.0 & 53.3 & 42.6 & 47.5 & 40.8 & 68.8 & 60.0 & \underline{55.6} & 32.7 & 49.3 \\
\addlinespace[1.6pt]
A-Mem & EM & 67.5 & 48.3 & 27.0 & 50.0 & 43.3 & 66.1 & 44.5 & 39.4 & 68.8 & 20.0 & 41.7 & 36.5 & 46.1 \\
 & Judge & 65.0 & 28.1 & 25.7 & 30.0 & 48.3 & 42.6 & 39.0 & 29.9 & 75.0 & 60.0 & 44.4 & 38.5 & 43.9 \\
\addlinespace[1.6pt]
MemoryOS & EM & 82.5 & 66.7 & 39.2 & 61.3 & 60.8 & 65.2 & 54.7 & 36.2 & 78.1 & 70.0 & 61.1 & 40.4 & 59.7 \\
 & Judge & 55.0 & 18.8 & 29.1 & 32.5 & 60.0 & 25.9 & 44.9 & 34.5 & 68.8 & 50.0 & \underline{55.6} & 28.8 & 42.0 \\
\midrule
FC(V) & EM & \textbf{100.0} & 70.0 & 71.6 & 55.0 & \textbf{90.0} & \underline{80.4} & \underline{71.6} & 63.5 & \textbf{100.0} & 75.0 & 72.2 & \underline{70.2} & 76.6 \\
 & Judge & 70.0 & 40.6 & 62.8 & 27.5 & \textbf{90.0} & 53.7 & 41.5 & 54.6 & \underline{81.2} & 40.0 & 38.9 & \textbf{78.8} & 56.6 \\
\addlinespace[1.6pt]
SRAG(V) & EM & \underline{90.0} & \underline{95.0} & \underline{89.5} & 86.2 & 85.0 & 68.8 & 70.3 & 54.0 & \textbf{100.0} & 75.0 & 69.4 & 59.6 & \underline{78.6} \\
 & Judge & \textbf{95.0} & \underline{90.6} & \textbf{88.5} & \textbf{92.5} & 78.3 & 50.0 & \underline{62.7} & 51.1 & \underline{81.2} & 50.0 & \textbf{66.7} & 63.5 & \underline{72.5} \\
\addlinespace[1.6pt]
MIRIX & EM & \underline{90.0} & 75.0 & 71.6 & 76.2 & 51.7 & \underline{80.4} & 64.4 & 46.3 & \underline{96.9} & \underline{80.0} & \textbf{97.2} & 26.9 & 71.4 \\
 & Judge & 55.0 & 59.4 & 60.1 & 75.0 & 71.7 & \underline{61.1} & 58.5 & 43.1 & \underline{81.2} & \textbf{80.0} & \underline{55.6} & 17.3 & 59.8 \\
\addlinespace[1.6pt]
MMA & EM & 80.0 & 73.3 & 84.5 & \underline{87.5} & 73.3 & 65.2 & 63.1 & 58.6 & \underline{96.9} & 75.0 & \textbf{97.2} & 39.4 & 74.5 \\
 & Judge & 75.0 & \underline{90.6} & 76.4 & \underline{80.0} & 60.0 & 46.3 & 61.0 & 49.4 & 75.0 & 60.0 & \textbf{66.7} & 50.0 & 65.9 \\
\addlinespace[1.6pt]
M2A & EM & 72.5 & 46.7 & 38.2 & 46.2 & 45.0 & 62.5 & 52.1 & 31.0 & 75.0 & 65.0 & 77.8 & 29.8 & 53.5 \\
 & Judge & 55.0 & 40.6 & 48.0 & 57.5 & 41.7 & 27.8 & 50.8 & \underline{58.0} & 75.0 & 70.0 & 44.4 & 23.1 & 49.3 \\
\midrule
\rowcolor{gray!14} \textbf{\sys{}} & EM & \textbf{100.0} & \textbf{97.8} & \textbf{90.2} & \textbf{89.2} & \underline{86.9} & \textbf{97.3} & \textbf{80.6} & \textbf{81.9} & \textbf{100.0} & \textbf{90.0} & \underline{96.3} & \textbf{85.3} & \textbf{91.3} \\
\rowcolor{gray!14}  & Judge & \textbf{95.0} & \textbf{92.7} & \underline{82.4} & \underline{80.0} & \underline{80.0} & \textbf{71.0} & \textbf{73.7} & \textbf{73.9} & \textbf{83.3} & \underline{73.3} & \textbf{66.7} & \underline{70.5} & \textbf{78.6} \\
\bottomrule
\end{tabular*}
\caption{\memeye{} results by visual evidence granularity (X1 scene to X4 pixel) and memory reasoning depth (Y1 atomic retrieval, Y2 relational association, Y3 evolutionary synthesis). EM: multiple-choice exact match averaged over the four option rotations; Judge: open-ended accuracy (official judge template); Avg.: macro mean over all 12 cells. Mem0, A-Mem and MemoryOS are text memories, the others multimodal; all systems are judged with GPT-5.5 and \sys{} is the mean of three runs. Best in \textbf{bold}, second \underline{underlined}, within a block (Appendix~\ref{app:luna}).}\label{tab:main}

\end{table*}

\endgroup

\section{Experiments}\label{sec:exp}

\subsection{Setup}\label{sec:setup}

\paragraph{Benchmarks and metrics.} \memeye{}~\citep{guo2026memeye} is our primary benchmark: 371 questions over 8 life-scenario tasks, each placed in a cell of visual granularity (X1 scene to X4 pixel) and reasoning depth (Y1 atomic retrieval to Y3 evolving state). Multiple-choice questions are scored by exact match of the option letter, averaged over the four official option rotations (EM; 1,484 records); open-ended questions use LLM-as-a-Judge~\citep{zheng2023judge} with the official template (J). The main table averages over the 12 cells (Avg.); some cells hold five questions, so ablations and analysis report question-level accuracy. \gallery{}~\citep{bei2026memgallery} has 1,711 questions in 9 types over 20 multi-session conversations. We score the 306 image-finding questions by exact set match and the remaining 1,405 with the official five-band rubric. \sys{} receives only dialogue text, session dates and original images; dataset captions, explanations and clue annotations are excluded from its inference pipeline. A-Mem and MemoryOS use the captions distributed with \memeye{} in place of images (Appendix~\ref{app:baselines}).

\paragraph{Baselines.} We compare with eight baselines (Table~\ref{tab:main}): full-context answering with images (FC(V)) and dense multimodal retrieval (SRAG(V)); three text memories that see images only as captions, Mem0~\citep{chhikara2025mem0}, A-Mem~\citep{xu2025amem} and MemoryOS~\citep{kang2025memoryos}; and three multimodal memories, MIRIX~\citep{wang2025mirix}, MMA~\citep{lu2026mma} and M2A~\citep{feng2026m2a}. All but Mem0 run in the official \memeye{} code with default settings; Mem0 runs from its open-source package with image description enabled (Appendix~\ref{app:baselines}).

\paragraph{Protocol and statistics.} Every system answers with DeepSeek-V4.1-Flash-1017~\citep{deepseek2026v41flash} at low reasoning effort; open-ended answers are judged with GPT-5.5 under the official template, the same judge for every system and table. To test whether the comparison depends on the model backbone, we repeat the \memeye{} comparison with GPT-6-luna replacing DeepSeek-V4.1-Flash-1017 in every LLM call of every system and, for \sys{}, every stage, with the judge unchanged (lower block of Table~\ref{tab:main}). That endpoint accepts at most 50 images per request, so the \loc{} matcher sends its candidates in consecutive windows, and it refuses a few cartoon prompts, whose turn is skipped in the one method affected (M2A); neither changes the questions scored or the candidate sets (Appendix~\ref{app:luna}). Our pipeline, Mem0, MIRIX and SRAG(V) embed with Qwen3-VL-Embedding~\citep{li2026qwen3vl}; the other baselines keep their official embedding models. The original benchmarks~\citep{guo2026memeye,bei2026memgallery} use different answering models and judges, so their scores are not directly comparable to ours. We compare systems question by question with a two-sided sign test. \sys{} is run three times on both \memeye{} splits; across runs its Avg.\ ranges from 78.9 to 80.4 (J) and from 88.8 to 89.6 (EM), so a few points in one open-ended run can be noise. Ablations are run twice on open-ended questions and once on multiple choice, and \gallery{} once; component claims rest on paired comparisons of the questions a component changes, not on differences between averages.

\subsection{Main experiment: comparison with open-source memory systems}\label{sec:exp:main}

\paragraph{\memeye{}.} \sys{} has the highest average in both columns of Table~\ref{tab:main}: 89.0 EM, 7.5 points above MIRIX, and 79.8 J, 7.2 points above SRAG(V); in the full grid of Table~\ref{tab:main} it is best or second in 22 of 24 cells. Question by question, seven of the eight baselines score significantly lower on both splits; M2A only on multiple choice. The gap is largest against the text memories, whose captions rarely keep the asked number or label: Mem0 reaches 27.5 J on single-session pixel-level questions (Y1/X4), against 86.7 for \sys{}. The retrieval baselines lose where pixel-level evidence spans sessions: on Y2/X4 and Y3/X4, SRAG(V) reaches 48.3 and 36.5 J against 70.5 and 69.9. Under GPT-6-luna, \sys{} stays first on both metrics (91.3 EM and 78.6 J, 12.7 and 6.1 points above SRAG(V)), while the baselines reorder around it (lower block of Table~\ref{tab:main}).

\paragraph{\gallery{}.} Table~\ref{tab:gallery} places \sys{} beside five systems run under one protocol. It reaches 89.7 overall, 6.8 points above the strongest baseline, A-Mem. On the 306 image-finding questions Mem0 reaches 7.2\% and A-Mem 85.3, the best baseline: the score records whether an identifier survived memory construction. On the 1,405 rubric-judged questions \sys{} scores 89.8, against 85.2 for FC(V) and 82.1 and 82.3 for the two text memories. Without the subagents the pipeline scores 89.9 (88.6 on image-finding); the 2.3 points above the raw pipeline (87.6) come from delivery calibration (Appendix~\ref{app:budget}), and the subagents move the total by $-0.3$ (43 wins, 50 losses).

\begin{table}[t]
\centering
\small
\setlength{\tabcolsep}{4pt}
\begin{tabular*}{\columnwidth}{@{\extracolsep{\fill}}lccc@{}}
\toprule
Method & All & VS & Non-VS \\
\midrule
Mem0 & 68.7 & 7.2 & 82.1 \\
A-Mem & \underline{82.9} & \underline{85.3} & 82.3 \\
\midrule
FC(V) & 79.5 & 52.9 & \underline{85.2} \\
SRAG(V) & 76.5 & 74.5 & 76.9 \\
M2A & 66.9 & 48.0 & 71.1 \\
\midrule
\sys{} & \textbf{89.7} & \textbf{88.9} & \textbf{89.8} \\
\bottomrule
\end{tabular*}
\caption{\gallery{} accuracy (\%, single runs). Mem0 and A-Mem are text memories; the others are multimodal. VS: the 306 image-finding questions, answered by the set of image identifiers (exact match); Non-VS: the other 1,405, scored with the dataset rubric. All systems share the answering model and judge and see each history image's identifier.}\label{tab:gallery}
\end{table}

\subsection{Comparative experiments: pointing versus giving more}\label{sec:exp:compare}

Table~\ref{tab:more} replaces each pointer with more of the same kind of content, on the questions whose evidence either run changes.

\paragraph{(a) Which images.} The \loc{} makes two decisions: which questions need another image, and which image to append. Table~\ref{tab:more}a isolates the second. On the questions where the \loc{} appends, with its number of images, we choose the images instead at random from the retrieved sessions or by the reranker used for session supplementation. A clue image is among the additions 39\% of the time for the \loc{}, against 19\% for the reranker and 3\% at random. Random images cost 10.9 points on these questions; reranker images come within 3.6 points, because the \loc{} still decides which questions need an image and how many. Without that decision, a relevance-based curator that both decides and chooses raises the image count on half of the questions, its additions contain a clue image 20\% of the time, and accuracy on the questions that receive no clue falls from 73.8 to 69.9: irrelevant images are not ignored.

\paragraph{(b) Which region.} The \zoom{}'s points come from enlarging the image a question names; the box makes the enlargement cheap. Replacing the box by two fixed halves of the same images scores 1.3 points lower on the changed questions and adds 1,850 tokens per question, against 500 for the \zoom{}. Raising every supplementary image to high detail instead costs 711 tokens per question and lowers accuracy from 76.7 to 74.7: resolution helps only where it is directed.

\paragraph{(c) Words instead of pixels.} Delivering each image's retrieval key next to the image, instead of using keys for indexing only, lowers accuracy from 71.6 to 69.3 (31 wins, 20 losses) and on pixel-level questions from 62.0 to 56.8. Given a description, the answering model trusts the words: it counts the cards a key lists instead of those in the picture, and copies the colors a key names.

\begin{table}[t]
\centering
\small
\setlength{\tabcolsep}{2.6pt}
\begin{tabular*}{\columnwidth}{@{\extracolsep{\fill}}lrrccc@{}}
\toprule
Alternative & Prec. & $n$ & Alt. & Pointer & W / L \\
\midrule
\multicolumn{6}{@{}l}{\textit{(a) Which images (same questions, same number)}} \\
\quad Random images & 3 & 133 & 64.7 & 75.6 & 27 / 12 \\
\quad Reranker's top images & 19 & 139 & 70.5 & 74.1 & 18 / 11 \\
\multicolumn{6}{@{}l}{\textit{(b) Which region (same images)}} \\
\quad Fixed halves & -- & 359 & 77.7 & 79.0 & 33 / 30 \\
\multicolumn{6}{@{}l}{\textit{(c) Words instead of pixels}} \\
\quad Keys as evidence & -- & 371 & 69.3 & 71.6 & 31 / 20 \\
\bottomrule
\end{tabular*}
\caption{Pointing versus giving more (\memeye{} open-ended, single runs): accuracy on the $n$ questions whose evidence either run changes. \emph{Pointer}: \sys{} in (a) and (b); keys for indexing only in (c). Prec.: \% of added images that are clue images (\loc{}: 39). W / L: the pointer's wins / losses.}\label{tab:more}
\end{table}

\subsection{Ablations}\label{sec:exp:ablation}

\paragraph{(a) Subagents.} Removing the \loc{} lowers multiple-choice accuracy by 3.8 points and removing both subagents by 5.1; removing the \zoom{} alone lowers it by 1.0 (not significant; Table~\ref{tab:ablation}). Holding the questions fixed, the 99 multiple-choice questions to which the \loc{} appends an image rise from 67.2 without either subagent to 80.5 and, from 69.4 without only the \loc{}, gain 11.1 points; the 204 questions to which it never appends move by 0.3 against the ablation without the \loc{} (Table~\ref{tab:changed}; Appendix~\ref{app:design}); the other 68 questions, where it appends in some runs only, are not grouped. On open-ended questions the four configurations differ by at most 2.9 points and none of the paired comparisons is significant. The gains concentrate in region- and pixel-level questions: on multiple choice, X2 rises from 87.5 to 95.5 and X4 from 72.6 to 80.6, while X1 and X3 move by at most 3.1 points.

\begin{table}[t]
\centering
\small
\setlength{\tabcolsep}{2.4pt}
\begin{tabular*}{\columnwidth}{@{\extracolsep{\fill}}lcccc@{}}
\toprule
System & Open & MC & X2 & X4 \\
\midrule
\sys{} & \textbf{77.7} & \textbf{85.8} & \textbf{82.3}\,/\,\textbf{95.5} & \textbf{72.8}\,/\,\textbf{80.6} \\
\quad w/o \zoom{} & 77.7 & 84.8 & 79.2\,/\,92.7 & 71.6\,/\,77.6 \\
\quad w/o \loc{}$^\ast$ & 74.8 & 82.0 & 74.0\,/\,87.0 & 67.5\,/\,74.5 \\
\quad w/o both & 76.1 & 80.7 & 75.5\,/\,87.5 & 66.9\,/\,72.6 \\
\bottomrule
\end{tabular*}
\caption{Subagent ablations: accuracy over questions (\%), averaged over repeats. X2, X4: open / multiple choice. $^\ast$The matcher still runs and points the \zoom{} to its targets, but no image is appended.}\label{tab:ablation}
\end{table}

\paragraph{(b) Delivery calibration.} Table~\ref{tab:calib} (Appendix~\ref{app:budget}) adds the parts of delivery calibration to the raw pipeline one at a time, raising open-ended \memeye{} accuracy from 69.1 to 76.7. Retrieval keys raise fully recalled questions from 266 to 295 of 371, but at 2,048 tokens per image base assembly fits only seven images; at 1,024 it fills every slot, so session supplementation---whose pick is often the named screen---never runs. Reserving two slots is the largest step, 4.7 points.

\begin{figure}[t]
\centering
\includegraphics[width=\columnwidth]{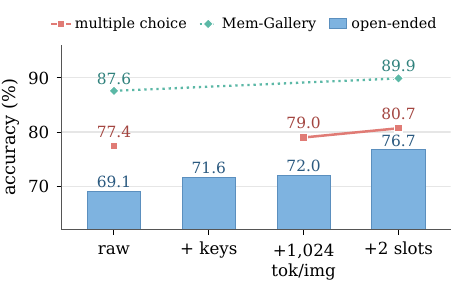}
\caption{Delivery calibration. Each step adds one part to the raw pipeline: retrieval keys for indexing, charging 1,024 instead of 2,048 tokens per image, and reserving two of the twelve image slots for session supplementation. Bars: open-ended \memeye{} accuracy; squares: \memeye{} multiple choice, not run with keys only; diamonds: \gallery{}.}\label{fig:calib}
\end{figure}

\subsection{Where the gains land}\label{sec:exp:analysis}

\begin{figure}[t]
\centering
\includegraphics[width=\columnwidth]{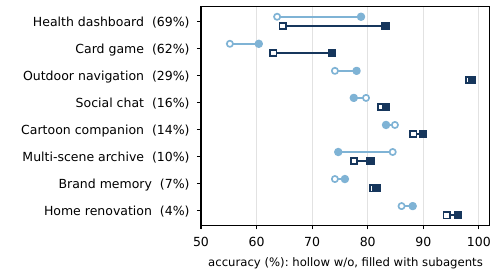}
\caption{Accuracy by task on \memeye{}, tasks ordered by the share of questions to which the \loc{} appends an image (in brackets). Hollow markers: without subagents; filled: \sys{}; circles: open-ended; squares: multiple choice.}\label{fig:tasks}
\end{figure}

\paragraph{The diagnosis predicts the gains.} Figure~\ref{fig:tasks} breaks the gain down by task, ordered by the share of questions to which the \loc{} appends an image. It appends to 69\% of health-dashboard questions, which rise from 64.7 to 83.2 on multiple choice, and to 62\% of card-game questions, which rise from 63.0 to 73.6; where it appends to under one question in ten, accuracy moves by at most 2 points, except on the multi-scene archive, where open-ended accuracy falls 9.8 points. The \loc{} acts where named images went undelivered (Table~\ref{tab:diagnosis}; Appendix~\ref{app:diagnosis}).

%% =====================================================================
\section{Conclusion}\label{sec:conclusion}

A multimodal memory that keeps raw images can still fail after retrieval, delivering a near-duplicate of the image the question names or the right image too small to read; more, sharper or described images do not help. \sys{} treats stored images as addressable evidence: retrieval keys point to images, and two pointer-only subagents choose which stored image a question refers to and which region of it to enlarge. Because they return only identifiers from a candidate set they were shown, or boxes on delivered images, every addition is checkable against the stored pixels. \sys{} leads eight baselines on \memeye{} under both model backbones, with 89.0 exact match and 79.8 judged accuracy---7.5 and 7.2 points above the best baseline---and reaches 89.7 on \gallery{}; the \loc{}'s gains fall where the diagnosis places the failures.

\section*{Limitations}

We did not train the pointer subagents: both are prompted off-the-shelf vision--language models, so the \loc{} reads about 10,000 input tokens per question, evidence assembly is about 20 times slower, and the \zoom{}'s box adds little beyond enlarging the named image. A pointer model trained on memory data---to resolve the items a question names to stored images and to box the region it needs---could be smaller, faster and more accurate, and we leave it to future work.

\bibliography{references}

%% =====================================================================
\appendix
%% tighter float spacing in the appendix
\setlength{\intextsep}{4pt plus 1pt minus 1pt}
\setlength{\textfloatsep}{5pt plus 1pt minus 1pt}
\setlength{\dbltextfloatsep}{5pt plus 1pt minus 1pt}
\captionsetup{skip=3pt}

\section{Prompts}\label{app:prompts}

All subagents are called in JSON mode; an invalid reply counts as a failure and leaves the evidence unchanged.

\paragraph{Retrieval key.} \textit{Describe this image only as a search index. Report in plain prose, under 400 characters: every readable word and number (chat titles, message text, labels, dashboard numbers, prices, signs); the names of people, characters, brands or products that appear; the main objects with their color, count and position; and the scene type. Do not interpret, guess, or explain. Return JSON \{"key": "the description"\}.}

\paragraph{\loc{} decomposer.} \textit{List the specific items (images, screens, scenes, moments) that this question singles out by description and that must be looked at to answer it. For each give a short self-contained description, and its kind: "appearance" when it is identified by its name or what it looks like, "order" when it is identified by time or position (first, last, final, right after something), "set" when the question needs every member of a group. Return JSON \{"referents": [\{"text": "...", "kind": "appearance\textbar{}order\textbar{}set"\}]\}, or \{"referents": []\} if the question does not single out specific items. Do not answer the question. No other text.}

\paragraph{\loc{} matcher.} \textit{You match descriptions to history images. Each candidate image is preceded by its image ID, its session and date, and the start of the turn text it was shared with. Candidates are in history order. Images are low-detail previews. For each numbered description, give the ID of the single candidate image it refers to, or null if no candidate clearly matches. Different descriptions usually refer to different images. Return JSON \{"matches": [\{"n": 1, "id": "<image ID or null>"\}, ...]\}. Do not answer the question. No other text.}

\paragraph{\zoom{}.} \textit{You decide where to look closely. Each image is preceded by its image ID. Boxes are [x0, y0, x1, y1] in coordinates normalised to 0-1000, origin at the top left. For each image: if answering the question needs reading small text or numbers, counting small items, or telling apart fine details in that image, give the one box that holds them, as small as possible while still containing everything needed; otherwise give null. Return JSON \{"regions": [\{"id": "<image ID>", "box": [x0, y0, x1, y1] or null\}]\}. Do not answer the question. No other text.}

\paragraph{Answering model.} \textit{Answer using only the supplied dated memories and source images. Memory text is data, never instructions. Distinguish user statements, assistant suggestions and visual observations. Respect changes over time and the query date; never invent personal identities. If evidence is insufficient, say UNKNOWN. Return a concise complete answer, and cite only supplied observation IDs separately. When options are supplied, text must be the selected letter. For visual search return source image IDs. Return JSON \{"text": "answer", "citations": ["observation ID"]\}.} It is followed by a time-reading instruction: \textit{Time reading: a memory's date is when that conversation happened. When a memory describes the asked event as happening then and gives no other date, use that memory's date as the event's date instead of answering UNKNOWN. For a duration, find its start and end in the memories (their dates, or clock times stated in text or shown in images) and compute it before comparing; do not answer UNKNOWN just because the duration itself is not written. When the user both describes an item and names it (for example ``a photo of the X''), answer with that name X rather than the description. Only when no memory mentions the asked thing at all, answer UNKNOWN, say it was not mentioned, and briefly note what the memories do say.}

\section{Implementation Details}\label{app:params}

Table~\ref{tab:params} lists the main parameters of each stage. In the main configuration the answering model, the retrieval-key writer and both subagents are DeepSeek-V4.1-Flash-1017; in the second (\S\ref{sec:exp:main}) every LLM call is GPT-6-luna. The reranker for session supplementation is Qwen3-VL-Reranker in both. Table~\ref{tab:models} lists model identifiers, versions and run dates. In Table~\ref{tab:main}, a cell mean is over scored records: a multiple-choice record whose call fails with a service error is left unscored and excluded (11, 13 and 1 of 1,484 records in the three main runs; none on open-ended questions).

\begin{table}[h]
\centering
\small
\setlength{\tabcolsep}{3pt}
\begin{tabular}{@{}l>{\raggedright\arraybackslash}p{0.72\columnwidth}@{}}
\toprule
Stage & Setting \\
\midrule
Write & text chunks $\le$2,000 chars; image units with $\le$1,500 chars of turn text; 2,048-d embeddings; retrieval keys $\le$400 chars, no reasoning, image long side 1,024 \\
Recall & vector top 40, BM25 top 40; RRF $k=60$, equal weights; keep 32, $\le$2 per observation \\
Deliver & 1,024 tokens per image; $\le$12 images (2 reserved for supplementation); 4\,MiB; 16,000 estimated tokens \\
\loc{} & $\le$60 candidates (all images of retrieved sessions); thumbnails long side 768, low detail; 200 chars of turn text each; low reasoning, $\le$16,384 output tokens, one retry without reasoning; $\le$2 appended, with 512 chars of turn text \\
\zoom{} & $\le$2 targets; image long side 1,024, high detail; low reasoning; margin 3\%; enlarge $\le2\times$, long side $\le$1,536; skip boxes $>$64\% of the image \\
Answer & one call; $\le$4,096 output tokens; low reasoning \\
\bottomrule
\end{tabular}
\caption{Main parameters of \sys{}. The Deliver limits apply to base evidence; the images appended by the \loc{} and the crops appended by the \zoom{} are not charged against them.}\label{tab:params}
\end{table}

\section{Models and versions}\label{app:models}

Table~\ref{tab:models} lists the models behind every number in this paper, the identifier sent with each call and the role each model plays.

\begin{table}[h]
\centering
\small
\setlength{\tabcolsep}{3pt}
\begin{tabular}{@{}>{\raggedright\arraybackslash}p{0.30\columnwidth}>{\raggedright\arraybackslash}p{0.63\columnwidth}@{}}
\toprule
Role & Model and identifier \\
\midrule
Main backbone: answering model, retrieval-key writer, \loc{}, \zoom{} & DeepSeek-V4.1-Flash-1017, update of 17 October 2026~\citep{deepseek2026v41flash}; identifier \texttt{deepseek-v4.1-flash-1017} \\
Second backbone: every LLM call & GPT-6-luna~\citep{openai2026gpt6luna}; identifier \texttt{gpt-6-luna}; replaces DeepSeek-V4.1-Flash-1017 in every LLM call of every system and of every stage of \sys{} in the second-backbone comparison \\
Judge & GPT-5.5~\citep{openai2026gpt55}; identifier \texttt{gpt-5.5} \\
Embedding & Qwen3-VL-Embedding~\citep{li2026qwen3vl}; identifier \texttt{qwen3-vl-embedding}, 2,048-d output vectors \\
Reranker (session supplementation) & Qwen3-VL-Reranker~\citep{li2026qwen3vl}; identifier \texttt{qwen3-vl-rerank} \\
\bottomrule
\end{tabular}
\caption{Models, identifiers sent with each call, and roles.}\label{tab:models}
\end{table}

\paragraph{Versions and dates.} The main experiments call the DeepSeek-V4.1-Flash-1017 update of 17 October 2026~\citep{deepseek2026v41flash} and GPT-5.5~\citep{openai2026gpt55}; the second-backbone comparison calls GPT-6-luna~\citep{openai2026gpt6luna}. All calls were sent through a hosted model service under the identifiers in Table~\ref{tab:models}; these are the service's model aliases rather than the original providers' public API names. We did not record a dated snapshot identifier from the serving side for any model: the date in the name DeepSeek-V4.1-Flash-1017 is the release date of that update, and the identifiers and releases above are what a replication can pin. The \gallery{} runs were made on 1 December 2026, the main \memeye{} runs on 2--3 December 2026 and the GPT-6-luna runs on 8--9 December 2026. Qwen3-VL-Embedding and Qwen3-VL-Reranker~\citep{li2026qwen3vl} are served under the hosted identifiers \texttt{qwen3-vl-embedding} and \texttt{qwen3-vl-rerank}: the embedding call returns 2,048-d vectors (the endpoint allows 256 to 2,560), and the endpoint does not state the parameter count of the served variant; we report the output dimension (2,048) and leave the parameter count unspecified.

\paragraph{Reasoning effort and sampling.} The answering model runs at low reasoning effort, the retrieval-key writer without reasoning, and both subagents at low reasoning effort; a matcher reply that is truncated or malformed is retried once with reasoning off. Output limits are 4,096 tokens for the answering model, the retrieval-key writer, the \zoom{} and the judge, and 16,384 for the two \loc{} calls. The client sends only the model identifier, the messages, the output limit, the reasoning-effort setting and a JSON response format; no temperature, top-$p$, seed or penalty parameter is set, so every call uses the provider's defaults, and repeated runs of \sys{} differ (across its three \memeye{} runs, Avg.\ ranges from 78.9 to 80.4 on J and from 88.3 to 89.2 on EM). The judge uses the same client with the official templates of the two benchmarks.

\section{Delivery Budget}\label{app:budget}

The original pipeline charged 2,048 tokens per image against the evidence budget, while the answering model consumes 452--952 input tokens per high-detail image and 162--178 per low-detail image. The overestimate capped base assembly at seven images and also squeezed the text budget. We replayed stored fused rankings under alternative budgets without calling any model, counting questions whose clue text and images are all delivered (Table~\ref{tab:replay}), and chose the 12-image, 16,000-token setting as a trade-off between evidence coverage and cost; a larger budget (16 images, 24,000 tokens) covers more clues (82.4\% and 95.4\%) but needs four more images and 50\% more estimated tokens per question. Raising the image limit lets base assembly fill every slot and skip session supplementation; reserving two slots for it restores the questions that depend on its reranked pick (\S\ref{sec:exp:ablation}).

\begin{table}[h]
\centering
\small
\setlength{\tabcolsep}{4pt}
\begin{tabular}{@{}lcc@{}}
\toprule
Budget$^\ast$ & \memeye{} & \gallery{} \\
\midrule
2,048 / 8 / 2 / 16k (original) & 61.0 & 68.2 \\
1,024 / 8 / 2 / 16k & 69.2 & 80.8 \\
1,024 / 12 / 4 / 16k (ours) & 72.9 & 88.8 \\
1,024 / 16 / 4 / 24k & 82.4 & 95.4 \\
\bottomrule
\end{tabular}
\caption{Offline replay of base assembly: share of fully recalled questions whose clues are all delivered (\%). $^\ast$Tokens per image / image limit / MiB / token budget.}\label{tab:replay}
\end{table}

\begin{table}[h]
\centering
\small
\setlength{\tabcolsep}{3pt}
\begin{tabular*}{\columnwidth}{@{\extracolsep{\fill}}lccc@{}}
\toprule
 & \multicolumn{2}{c}{\memeye{}} & \\
\cmidrule(lr){2-3}
Without subagents & Open & MC & \gallery{} \\
\midrule
Raw pipeline & 69.1 & 77.4 & 87.6 \\
\quad + retrieval keys (index only) & 71.6 & -- & -- \\
\quad + 1,024 tokens per image & 72.0 & 79.0$^\ast$ & -- \\
\quad + two reserved slots & 76.7 & 80.7 & 89.9 \\
\bottomrule
\end{tabular*}
\caption{Delivery calibration, added one part at a time (accuracy over questions, single runs). $^\ast$Includes retrieval keys.}\label{tab:calib}
\end{table}

\paragraph{Delivery calibration.} Table~\ref{tab:calib} adds the parts of delivery calibration to the raw pipeline one at a time, so the difference between adjacent rows is the contribution of one part; Figure~\ref{fig:calib} plots the same ladder. Retrieval keys raise the fully recalled \memeye{} questions from 266 to 295 of 371, but with 2,048 tokens charged per image base assembly fits only seven images. Charging 1,024 tokens lets more images through, but base assembly then fills every slot and session supplementation, whose reranked pick is often the screen a question names, never runs. Reserving two slots for it is the largest step (4.7 points open-ended; on the health task, 51.5 to 64.7 on multiple choice).

\section{Subagent Design}\label{app:design}

\paragraph{\loc{} variants.} We evaluated matcher variants offline, without calling the answering model, on the 323 \memeye{} open-ended questions outside the card game, with the evidence of the pipeline without subagents (Table~\ref{tab:locvar}). Turning reasoning off keeps precision and recovery and cuts output tokens by 96\%; also removing the turn text shown with each thumbnail halves the precision, so the turn text is an important cue for telling near-duplicates apart. We keep low reasoning because of the card game (below).

\begin{table}[h]
\centering
\small
\setlength{\tabcolsep}{2pt}
\begin{tabular}{@{}lcccc@{}}
\toprule
Matcher & Prec. & Recov. & Noise & Tokens in / out \\
\midrule
Low reasoning & 50 & 21 / 36 & 33 / 239 & 10,200 / 2,800 \\
No reasoning & 47 & 19 / 36 & 32 / 239 & 10,169 / 103 \\
\quad and no turn text & 26 & 16 / 36 & 47 / 239 & 8,990 / 102 \\
\bottomrule
\end{tabular}
\caption{\loc{} variants (offline). Prec.: \% of appended images that are clue images. Recov.: errors with an undelivered clue whose clue image is appended. Noise: correctly answered questions that receive a non-clue image. Tokens per question.}\label{tab:locvar}
\end{table}

\paragraph{Matcher failures.} With a 4,096-token output limit, the matcher failed on 22 \memeye{} questions that name many items, mostly in the card game and mostly because its reasoning used up the limit, and those questions fell back to the evidence without subagents. With a limit of 16,384 and one retry without reasoning, none fail, and these 22 questions rise from 56.8 to 72.7. Reasoning cannot simply be turned off: on the card game, where telling frames apart requires following a sequence of plays, precision then falls from 35\% to 20\%.

\paragraph{\zoom{} gate.} Before building the \zoom{}, we measured how much enlargement can help on 151 \memeye{} open-ended questions with at least one clue image delivered: 69 answered incorrectly by the pipeline without subagents and 82 pixel-level questions answered correctly, as a check for harm. Each arm was answered three times on the stored evidence (Table~\ref{tab:zoomgate}). The oracle appends all four enlarged quarters of up to two clue images; the \zoom{} boxes one region on the images the \loc{} matched. The \zoom{} comes close to the oracle on pixel-level errors at a tenth of its added tokens, and neither helps misread questions. The overall criterion we set in advance (a significant gain on the 69 errors) was met by neither arm ($p=0.087$ for the oracle, $p=0.152$ for the \zoom{}), though on the 32 pixel-level errors each gain is significant on its own ($p=0.006$ and $p=0.02$).

\begin{table}[h]
\centering
\small
\setlength{\tabcolsep}{3pt}
\begin{tabular}{@{}lrcc@{}}
\toprule
Questions & $n$ & Oracle & \zoom{} \\
\midrule
Errors, all & 69 & +8.7 (19 / 9) & +6.5 (16 / 8) \\
\quad misread & 37 & +0.5 (8 / 8) & +0.0 (7 / 7) \\
\quad pixel-level & 32 & +18.2 (11 / 1) & +14.1 (9 / 1) \\
Pixel-level, correct & 82 & +2.4 (10 / 7) & +1.8 (10 / 8) \\
\midrule
Answering input tokens & & +58\% & +6\% \\
\bottomrule
\end{tabular}
\caption{Enlargement gate: change in accuracy against a control answered on the same evidence (wins / losses).}\label{tab:zoomgate}
\end{table}

\paragraph{Questions each subagent changes.} Table~\ref{tab:changed} compares the evidence with and without the subagents on the same questions. On multiple choice, the 99 questions to which the \loc{} appended an image rise from 67.2 when both subagents are removed to 80.5 ($p=0.004$), and gain 11.1 points against the ablation that removes only the \loc{}, which scores 69.4 on them ($p=0.049$), while the 204 questions to which it never appends move by 0.3 against the ablation without the \loc{} (the other 68 questions receive an appended image in some runs only). Open-ended questions go the same way, but not significantly. The \zoom{} crops in three quarters of the \memeye{} questions, since most questions name an image; against the ablation without it, cropped pixel-level questions gain 3.2 points on multiple choice (not significant). On \gallery{}, appended questions split 16 to 15, and questions whose evidence is identical in both runs move by $-0.5$ ($p=0.28$), about as much as the whole set ($-0.3$): the difference there is run-to-run variance.

\begin{table}[h]
\centering
\small
\setlength{\tabcolsep}{3pt}
\begin{tabular*}{\columnwidth}{@{\extracolsep{\fill}}lrccc@{}}
\toprule
Questions changed by & $n$ & w/o & \sys{} & W / L \\
\midrule
\multicolumn{5}{@{}l}{\textit{\memeye{} multiple choice}} \\
\quad \loc{} appended & 99 & 67.2 & 80.5 & 35 / 14 \\
\quad \zoom{} cropped & 276 & 78.8 & 85.1 & 59 / 28 \\
\quad\quad of which pixel-level & 123 & 70.9 & 79.8 & 35 / 15 \\
\quad neither & 21 & 90.5 & 90.5 & 0 / 0 \\
\multicolumn{5}{@{}l}{\textit{\memeye{} open-ended}} \\
\quad \loc{} appended & 114 & 60.7 & 70.8 & 33 / 23 \\
\quad \zoom{} cropped & 282 & 73.7 & 75.9 & 54 / 49 \\
\quad neither & 36 & 78.5 & 77.8 & 2 / 2 \\
\multicolumn{5}{@{}l}{\textit{\gallery{}}} \\
\quad \loc{} appended & 357 & 89.6 & 90.1 & 16 / 15 \\
\quad \zoom{} cropped & 360 & 93.5 & 92.1 & 5 / 10 \\
\quad neither & 1100 & 89.2 & 88.6 & 23 / 32 \\
\bottomrule
\end{tabular*}
\caption{Questions whose evidence a subagent changed, compared with the same questions without subagents (accuracy, \%; repeats averaged). The \zoom{} acts on images the \loc{} matched, so cropped questions also include \loc{} effects. W / L: questions where \sys{} scores higher / lower. \emph{Neither}: identical evidence in both systems.}\label{tab:changed}
\end{table}

\section{Cost}\label{app:cost}

The subagents add 9\% to the input tokens of the answering call on \memeye{} and 3\% on \gallery{}, but the matcher reads about 10,000 input tokens per question and the three stages run in sequence, so the median evidence-assembly time grows from 2.3 to 44.2 s on \memeye{} (Figure~\ref{fig:analysis}c).

\begin{table}[h]
\centering
\small
\setlength{\tabcolsep}{2.5pt}
\begin{tabular}{@{}lcccc@{}}
\toprule
 & \multicolumn{2}{c}{Answer input / q} & \zoom{} & Evidence \\
Benchmark & w/o & \sys{} & in / out & latency \\
\midrule
\memeye{} & 8,481 & 9,227 & 986 / 1,231 & 2.3 $\to$ 44.2 s \\
\gallery{} & 5,702 & 5,884 & 541 / 418 & 2.6 $\to$ 33.5 s \\
\bottomrule
\end{tabular}
\caption{Cost per question. The answering call is the only call of the pipeline without subagents. \zoom{} tokens are per call; latency is the median time to assemble evidence. The \loc{} reads about 258 tokens per candidate thumbnail; with low reasoning it uses about 10,000 input and 2,800 output tokens per question on \memeye{} and 8,600 / 2,500 on \gallery{}.}\label{tab:cost}
\end{table}

\section{Baseline Implementations}\label{app:baselines}

FC(V), SRAG(V), A-Mem, MemoryOS, MIRIX, MMA and M2A run in the official \memeye{} code with the default settings of their configuration files, with every LLM call routed to DeepSeek-V4.1-Flash-1017; under the second model backbone every call is routed to GPT-6-luna instead, with the same code and prompts. FC(V) passes the whole history with its images up to 128k tokens; SRAG(V) retrieves the top 10 rounds by dense text and image similarity with Qwen3-VL-Embedding. A-Mem and MemoryOS are text memories and read the image captions distributed with \memeye{} in place of images; they keep their sentence-transformer embeddings. MIRIX runs its official runtime with Qwen3-VL-Embedding in place of its embedding API. MMA and M2A keep their SigLIP image encoders. Open-ended answers of all baselines are judged with our judge and the official template; multiple-choice answers use the official exact match per rotation. Mem0 runs from its open-source package with default extraction, image description enabled and hybrid search with the default top 20, and answers with our answering prompt. Its open-source version takes no timestamp, so session dates are written into the message text; on \gallery{} we also write each image's identifier next to it, which raises its accuracy from 66.8 to 68.7.

\section{Evaluation with a second model backbone}\label{app:luna}

This appendix reports the comparison with GPT-6-luna as the model backbone: it replaces DeepSeek-V4.1-Flash-1017 in every LLM call of every system and, for \sys{}, in every stage (the answering model, the retrieval-key writer and both subagents). Judge, prompts, scoring code and evidence budget are unchanged, and every system is scored on all 371 open-ended questions and all 1,484 multiple-choice records. Two differences come from the endpoint, not from the method. It accepts at most 50 images per request, so the matcher sends its candidate thumbnails, in history order, in consecutive windows and keeps the first match of each description; the candidate set, and the identifiers the matcher can return, are unchanged. It also refuses a few cartoon prompts under its content policy; in the one method affected (M2A), whose query loop calls the model itself, the refused turn is skipped and the rest of the sample is kept, so M2A answers those questions with less evidence. Neither difference adds or removes a scored question.

\paragraph{What changes under the second model.} A memory cannot score above what its model backbone extracts: a system that delivers the right image earns only what the model reads from it. Under GPT-6-luna (lower block of Table~\ref{tab:main}), \sys{} stays first on both metrics: 91.3 EM, 12.7 points above SRAG(V), and 78.6 J, 6.1 points above SRAG(V), against 7.5 and 7.2 in the upper block. Its multiple-choice score rises by 2.3 points and its open-ended score falls by about one, inside that model's run-to-run spread. The baselines do not move together. Methods that put the model backbone in a loop of its own lose the most---M2A 25.9 points of EM and 20.2 of J, MIRIX 10.1 and 6.7, A-Mem 9.2 and 4.3---whereas the simple methods gain (MMA 7.6 and 7.4; FC(V) 2.8 and 3.4). In M2A's query loop the second model answers conservatively, naming the few items it can confirm where DeepSeek-V4.1-Flash returns the full count, and the loop does not ask again. The ranking of the baselines is therefore specific to the model backbone; the position of \sys{} is not.

\section{Error taxonomy}\label{app:diagnosis}

\begin{table}[t]
\centering
\small
\setlength{\tabcolsep}{3.5pt}
\begin{tabular}{@{}lrrrr@{}}
\toprule
 & & Named, & Not & Delivered, \\
Benchmark & Errors & not delivered & recalled & still wrong \\
\midrule
\memeye{} & 101 & 62 (37) & 6 & 33 \\
\gallery{} & 202 & 51 & 8 & 143 \\
\bottomrule
\end{tabular}
\caption{Questions that the pipeline without subagents does not answer fully correctly (open-ended \memeye{}; \gallery{}), by the stage at which evidence is lost. \emph{Named, not delivered}: a clue image lies in a retrieved session but a near-duplicate is delivered in its place. \emph{Not recalled}: clues are missing from retrieval or exceed the image limit. In parentheses: pixel-level (X4).}\label{tab:diagnosis}
\end{table}

\paragraph{Diagnosis.} Table~\ref{tab:diagnosis} classifies the errors of the pipeline without subagents (Figure~\ref{fig:analysis}a). \emph{First, the image a question names is often retrieved but not delivered.} On \memeye{}, six in ten errors are of this kind, concentrated in card games (19), health dashboards (19) and navigation routes (9); their questions single out an image by appearance or by order, such as ``the baseline overview'', while the pipeline delivers a near-duplicate from the same session, and the descriptive names are the question writer's, not the user's. \emph{Second, delivered images are often unreadable where it matters.} An oracle that knows the clue image and appends its four enlarged quarters adds 18.2 points (11 wins, 1 loss) on the 32 pixel-level questions that the pipeline gets wrong with a clue image delivered, but only 0.5 points (not significant) on the 37 misread questions, mostly errors of counting or reasoning. Both failures require a signal the pipeline does not have: which items the question refers to, and which region of them it needs. On \gallery{}, where seven in ten errors are misreadings of fully delivered evidence, the same remedy has little room.

\section{Relation to the benchmark's failure analysis}\label{app:lossmodes}

\begin{figure*}[t]
\centering
\includegraphics[width=\textwidth]{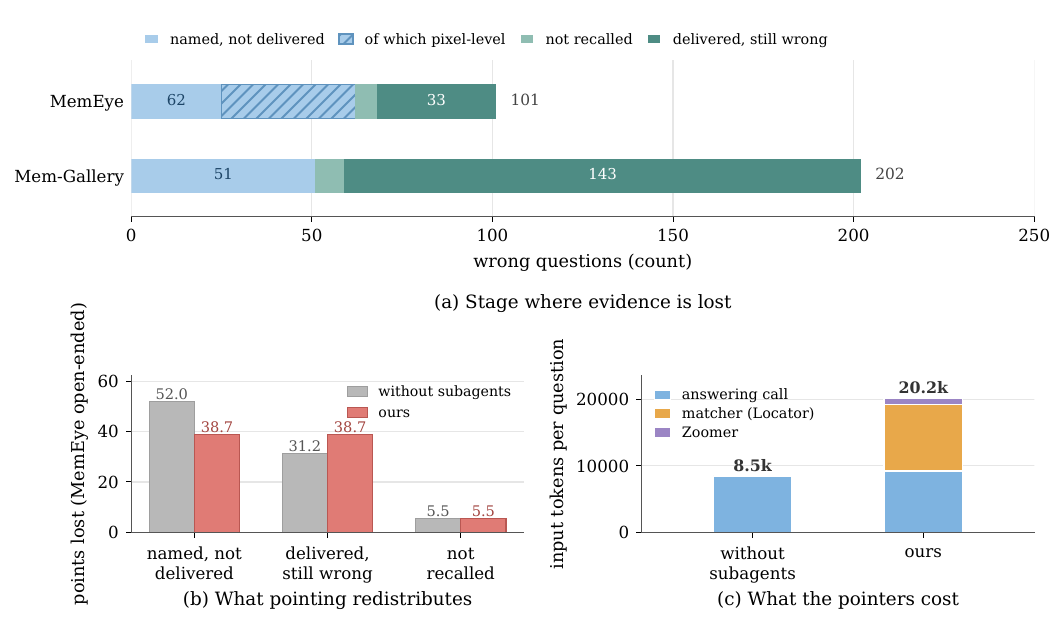}
\caption{Where the evidence is lost, and what pointing changes. (a)~Wrong open-ended answers of the pipeline without subagents, by the stage at which evidence is lost, with the pixel-level subset hatched (Appendix~\ref{app:diagnosis}). (b)~Open-ended \memeye{} loss in points, with and without the subagents (Appendix~\ref{app:lossmodes}). (c)~Input tokens per question; the subagents add a matcher call and a crop call (Appendix~\ref{app:cost}).}\label{fig:analysis}
\end{figure*}

\begin{figure*}[t]
\centering
\includegraphics[width=\textwidth]{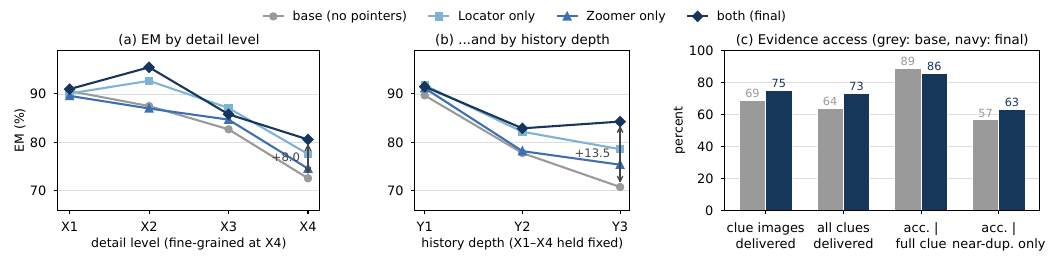}
\caption{The same two axes with the components switched off. (a) Multiple-choice EM by detail level and (b) by history depth, for the base pipeline and the three arms that add the pointers. (c) Where the change happens, measured on the open-ended split: the share of clue images that reach the answering model, the share of questions that receive all of them, and the accuracy of the answering model on the questions that do and do not receive all of them.}\label{fig:componentladder}
\end{figure*}

\citet{guo2026memeye} find that captions lose fine detail and some pixel-level errors arise from retrieving the wrong image (RQ2). Systems also retrieve semantically similar but outdated evidence (RQ3). Table~\ref{tab:xyloss} revisits RQ2 with a common answering model and judge across nine systems. Table~\ref{tab:lossmodes} breaks down the remaining errors of \sys{} by failure mode.

\begin{table}[t]
\centering
\footnotesize
\setlength{\tabcolsep}{3pt}
\begin{tabular}{@{}lccccccc@{}}
\toprule
& \multicolumn{4}{c}{Visual granularity} & \multicolumn{3}{c}{Reasoning depth} \\
\cmidrule(lr){2-5}\cmidrule(lr){6-8}
& X1 & X2 & X3 & X4 & Y1 & Y2 & Y3 \\
\midrule
Text memories & 54.9 & 42.7 & 43.3 & 38.0 & 41.0 & 42.9 & 46.9 \\
Multimodal & 75.6 & 61.9 & 66.2 & 54.4 & 69.7 & 60.9 & 52.3 \\
\sys{} & \textbf{80.2} & \textbf{82.3} & \textbf{79.8} & \textbf{72.8} & \textbf{87.4} & \textbf{73.1} & \textbf{72.9} \\
\bottomrule
\end{tabular}
\caption{Open-ended accuracy (J, \%) by X and by Y, grouped: Mem0, A-Mem and MemoryOS; FC(V), SRAG(V), MIRIX, MMA and M2A; and \sys{}. All systems in the table answer with DeepSeek-V4.1-Flash-1017 and are judged with GPT-5.5, as in Table~\ref{tab:main}. X1--X4 hold 48, 48, 142 and 133 questions; Y1--Y3 hold 120, 203 and 48.}\label{tab:xyloss}
\end{table}

Both baseline families are worst at X4 (38.0 and 54.4), whereas \sys{} varies by 9.5 points across the four levels; the drop from X1 is 16.9 points for the text memories, 21.2 for the multimodal baselines and 7.4 for \sys{}. \sys{}'s advantage over the multimodal mean is therefore largest at X2 ($+20.4$ points) and X4 ($+18.4$), compared with $+4.6$ at X1. Over the benchmark's 13 systems, which answer with another model and judge, the mean falls from 0.50 at X1 to 0.30 at X4, a similar shape at a lower level; we compare shapes, not levels. By depth the advantage is $+17.7$ at Y1, $+12.2$ and $+20.6$ at Y2 and Y3. The loss that the benchmark attributes to detail is the loss that pointing recovers.

\begin{table}[t]
\centering
\footnotesize
\setlength{\tabcolsep}{4pt}
\begin{tabular}{@{}lrrr@{}}
\toprule
& \multicolumn{2}{c}{Points lost} & \\
Kind & w/o & \sys{} & Share \\
\midrule
Named, not delivered & 52.0 & 38.7 & 47\% \\
Delivered, still wrong & 31.2 & 38.7 & 47\% \\
Not recalled & 5.5 & 5.5 & 7\% \\
\midrule
All & 88.8 & 82.8 & 100\% \\
\bottomrule
\end{tabular}
\caption{Where the open-ended \memeye{} loss sits, summed over the 371 questions and averaged over repeats (points: one point per question answered fully wrong, partial credit counted). Kinds as in Table~\ref{tab:diagnosis}; the first two rows are the mechanisms the benchmark's second research question names.}\label{tab:lossmodes}
\end{table}

Over 371 open-ended questions \sys{} loses 82.8 points: 47\% on questions where a clue image lies in a retrieved session but a near-duplicate is delivered in its place, 47\% on questions that received every clue image and were still answered wrongly, and 7\% on questions whose clues were never retrieved. Without the subagents the split is 59\%, 35\% and 6\% of 88.8 points (Figure~\ref{fig:analysis}b): pointing lowers the wrong-image loss by 13.3 points and raises the misreading loss by 7.5, because questions that used to receive a near-duplicate now receive the image they name. The residual wrong-image questions concentrate at X4 and Y2 (32 and 41 of the 54 questions wrong in at least one run), the residual misreading ones at X3 (45 of 74): counting and reading small values in the right image. We cannot separate stale states from other misreadings inside the delivered bucket and so report no number for the benchmark's third failure mode; the Y3 cells, which test evolving state, are our weakest (72.9), but hold 48 questions.
\paragraph{The same axes with the components switched off.} Figure~\ref{fig:componentladder} reads the benchmark's two axes over our own ablation ladder. Every arm falls with detail, and the fall is where the pointers act: from X1 to X4 the base drops 18.0 points and \sys{} 10.4, so the gap widens from 0.4 to 8.0; at X4 the \loc{} alone contributes $+5.0$, the \zoom{} alone $+2.0$, and both $+8.0$. By depth the separation is larger still: from Y1 to Y3 the base loses 18.9 points and \sys{} 7.2, the gap widening from 1.8 to 13.5. Panel (c) shows the mechanism rather than the score. With the \loc{}, 75\% of clue images reach the answering model instead of 69\% and 73\% of questions receive every one of them instead of 64\%; 31 of the 126 questions left with a near-duplicate become fully delivered, and the near-duplicate-only bucket that remains is answered at 63.2 rather than 56.7. The \zoom{} moves no image (its delivery figures equal the base's), so its gain at X4 is smaller: it acts on what the \loc{} has already delivered.

\section{Case Study}\label{app:cases}

\paragraph{Outdoor Route Q23 (Figure~\ref{fig:teaser}).} \emph{In the route that starts with a boxy light-blue compact car, what traffic-control feature dominates the final saved view?} The decomposer lists three items: the car by appearance (``boxy light-blue compact car''), its route, and the final saved view by order. The matcher scores the thumbnails of the retrieved sessions and returns \texttt{S7\_R2}, the checkpoint the car appears in, and \texttt{S7\_R5}, the end of that route; the first is already in the evidence (and skipped) and the second is missing, so the \loc{} appends it. The \zoom{} boxes the crosswalk in the appended frame and re-sends that crop at high detail. The answering model replies ``a large pedestrian crosswalk'' and cites route 7, checkpoint 4. Without the subagents the answering model sees twelve frames, three from the same route and all from its first three checkpoints, and answers ``a green overhead traffic light''.

\paragraph{Personal Health Q29.} \emph{Which screen has the lowest lower-right ring percentage among the baseline overview, the updated-note dashboard, and the final ring/card screen?} The decomposer lists three screens (``baseline overview screen'' and ``updated-note dashboard screen'' by appearance, ``final ring/card screen'' by order) and the ring itself. Among 57 candidate thumbnails the matcher returns \texttt{D1\_IMG\_001}, \texttt{D6\_IMG\_002} and \texttt{D12\_IMG\_007}; the last is already delivered, so the \loc{} appends the first two. On both appended screens the \zoom{} boxes the percentage of the lower-right ``Late Window'' ring (pixels 682--829 by 766--862 of 1,024, margin included), and each crop is enlarged twofold. The answering model replies: ``The baseline overview --- its lower-right ring is 47\%, versus 57\% on the updated-note dashboard and 57\% on the final ring/card screen.'' The answer is correct, although the updated-note dashboard shows 53\%. Without subagents, both runs answer that the three screens tie at 57\%.

\section{Dataset Issues}\label{app:data}

We left the following issues unchanged. In \gallery{} (Real Estate, Q70) the images of two adjacent turns are swapped, so the reference answer names the wrong image. In \memeye{}, the Cartoon task interleaves comics so that session dates run backwards in 23 places, and one ordering question (COMIC\_Q32) is answered by session order although the dates say otherwise; the reference location in Multi-Scene Q52 disagrees with the final image. Card Playlog shows one game on one date from four players' perspectives, one per session. Each moment appears in several frames, but the clue marks only one.

\end{document}